\documentclass[letterpaper]{article}
\usepackage[preprint]{aaai2027}
\usepackage[hyphens]{url}
\usepackage{graphicx}
\usepackage{amsmath}
\usepackage{amssymb}
\usepackage{natbib}
\usepackage{caption}
\usepackage{booktabs}
\title{M\(^2\)-Merge: Modality-Compatible Expert Merging for Multimodal Mixture-of-Experts Models}
\author{%
    Lin Li,
    Jiajun Yu,
    Yan Wang\corresponding
}
\affiliations{%
    Correspondence to Yan Wang (\texttt{cswy@imu.edu.cn})
}

\begin{document}
\maketitle

\begin{abstract}
Sparse activation lets multimodal Mixture-of-Experts (MoE) models compute with only a few experts per token, yet deployment still requires storing and keeping the full expert table resident in memory. Training-free expert merging addresses this bottleneck by consolidating redundant experts. Existing methods usually estimate redundancy from a single modality-agnostic token pool. We find that pooling text and visual tokens can obscure modality-specific expert roles: experts essential to the smaller population can receive diluted scores, and two experts can appear interchangeable while disagreeing on an entire population. We present M\(^2\)-Merge, a training-free framework that keeps modalities separate throughout merging: a unified modality-conditioned evidence framework profiles each expert, reserves protected merge centers for modality-specific and shared roles under a fixed budget, and scores candidate merges by agreement measured on each population separately. Grouped experts are then fused after neuron-permutation alignment in a low-rank subspace anchored to the center, and contracting the router to the centers yields a standard, physically smaller checkpoint. Experiments on Kimi-VL-A3B-Instruct and DeepSeek-VL2-Tiny show that this modality-conditioned consolidation consistently improves the accuracy--compression trade-off over training-free expert-merging baselines. At \(75\%\) expert reduction, M\(^2\)-Merge retains substantially more original performance than the strongest baseline while reducing peak memory by \(51.8\%\) and improving decoding throughput by \(1.74\times\).
\end{abstract}

\section{Introduction}
Mixture-of-Experts (MoE) architectures scale parameter capacity without a proportional increase in per-token computation: a router activates only a small subset of experts for each input \citep{shazeer2017outrageously,lepikhin2021gshard,fedus2022switch,du2022glam}. This conditional capacity underlies models such as Mixtral and DeepSeekMoE \citep{jiang2024mixtral,dai2024deepseekmoe} and has become common in multimodal large language models \citep{mustafa2022limoe,shen2023scaling,lin2024moellava,li2024unimoe}. Sparse activation lowers activated computation while the full expert table still has to be stored, loaded, and kept resident at inference time. This makes memory a practical deployment bottleneck for multimodal MoE backbones such as Kimi-VL and DeepSeek-VL2 \citep{kimi2025vl,wu2024deepseekvl2}. Training-free expert merging addresses this bottleneck by consolidating redundant experts into fewer physical networks using calibration data, without retraining \citep{he2023merging,li2023mergethencompress,chen2024hcsmoe,jha2026ream,li2026submoe}.

\begin{figure}[t]
\centering
\includegraphics[width=0.98\columnwidth]{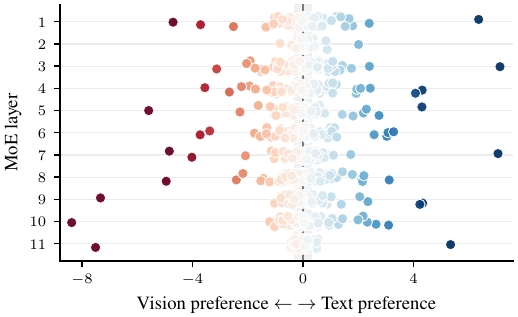}
\caption{Layer-wise modality-preference spectrum \(\widehat S_i^T-\widehat S_i^V\) of the 64 routed experts in DeepSeek-VL2-Tiny. Negative values indicate vision preference (red) and positive values indicate text preference (blue).}
\label{fig:modality-heatmap}
\end{figure}

The central question is therefore which experts can be merged without changing the behavior the model needs. Existing methods estimate redundancy from a single pooled calibration population. This pooled treatment is problematic for multimodal MoE models, where text and visual tokens form distinct routing populations with very different token counts. Figure~\ref{fig:modality-heatmap} visualizes this heterogeneity: every layer contains experts with text-specific, vision-specific, and shared roles. A pooled statistic can dilute experts essential for the smaller population and can overestimate agreement between experts that disagree on one population. Multimodal MoE redundancy should therefore be estimated from modality-conditioned evidence.

We present M\(^2\)-Merge, a training-free framework for modality-conditioned expert merging. It keeps text and visual evidence separate when estimating expert importance, allocating the retained expert budget, and evaluating candidate merges. The resulting groups are then merged into a smaller expert inventory and router without gradient-based optimization. This design preserves modality-specific capacity while retaining the deployment objective of structural compression.

Our contributions are as follows.
\begin{itemize}
\item \textbf{Modality-Conditioned Redundancy.} We formulate multimodal expert redundancy in terms of separate text and visual routing populations, showing how pooled consolidation can lose modality-specific information.
\item \textbf{Modality-Aware Group Formation.} We profile experts by modality, reserve retained centers for modality-specific and shared roles, and score candidate merges by agreement across both modalities.
\item \textbf{Training-Free Structural Merging.} We merge compatible experts and reconstruct a smaller router and expert table without retraining.
\end{itemize}

\section{Related Work}
\subsection{Sparse and Multimodal Mixture-of-Experts}
Mixture-of-experts models combine specialized predictors through a learned gate \citep{jacobs1991adaptive}. Sparsely gated architectures such as GShard, Switch Transformers, GLaM, and ST-MoE make this principle scalable through routing, load balancing, and stable sparse training \citep{shazeer2017outrageously,lepikhin2021gshard,fedus2022switch,du2022glam,zoph2022stmoe}. Multimodal MoE models extend conditional capacity to heterogeneous inputs: LIMoE studies language--image specialization \citep{mustafa2022limoe}, while sparse vision-language MoE models, MoE-LLaVA, Uni-MoE, and MoME introduce expert routing into multimodal pre-training and general-purpose models \citep{shen2023scaling,lin2024moellava,li2024unimoe,shen2024mome}. These works establish that multimodal experts specialize during training; we study how to consolidate an already-trained inventory without erasing that specialization.

\subsection{Expert Compression and Merging}
Post-training expert compression proceeds along two lines. Expert pruning discards modules according to activation frequency, router confidence, importance estimates, or diversity criteria \citep{lu2024notequal,xie2024moepruner,zhang2025diversifying}, and hybrid variants combine removal with neuron recombination or low-rank decomposition \citep{yang2024moei2,zhou2025dropping}. Pruning reduces the inventory but discards information encoded by the removed experts.

Expert merging instead transfers that information into a retained set. Early work established the practical value of consolidating selected experts \citep{he2023merging}. Later methods use routing policies to pick dominant experts and form groups \citep{li2023mergethencompress}, learn generalized experts by parameter consolidation \citep{park2024generalized}, cluster experts by output behavior \citep{chen2024hcsmoe}, align channels prior to fusion \citep{zhang2025channel}, or exploit router-weighted activations and shared parameter subspaces \citep{jha2026ream,li2026submoe}. The problem is related to model merging, where independently fine-tuned checkpoints or task vectors are combined under interference control \citep{wortsman2022modelsoups,yadav2023ties,tang2024weightmoe}. Effective as these methods are on language MoE models, each optimizes a single pooled notion of redundancy, which can obscure modality-specific expert roles in multimodal routing populations. M\(^2\)-Merge instead formulates structural expert merging for pretrained multimodal MoE models with redundancy measured separately on text and visual token populations.

\section{Method}
\begin{figure*}[t!]
\centering
\includegraphics[width=\textwidth]{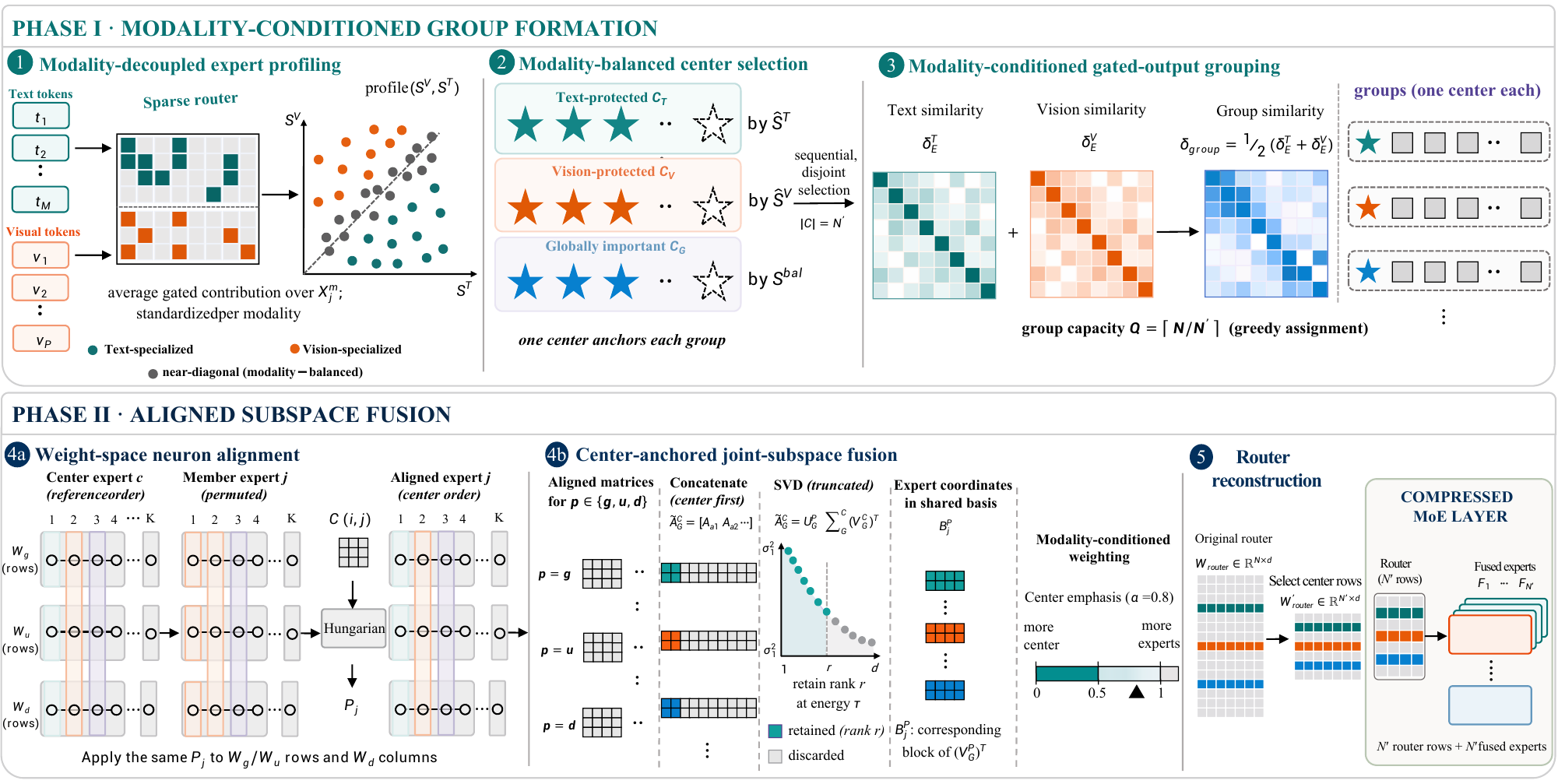}
\caption{Five-stage M\(^2\)-Merge workflow: modality-decoupled profiling, protected-center selection, modality-conditioned grouping, aligned subspace fusion, and router reconstruction.}
\label{fig:overview}
\end{figure*}

\subsection{Problem Formulation and Overview}
Consider a multimodal sparse MoE layer with \(N\) routed experts. For a token
representation \(x\), the router produces a sparse routing weight
\(\pi_i(x)\) for expert \(i\), and the layer output is
\begin{equation}\label{eq:moe-output}
y(x)=\sum_{i=1}^{N}\pi_i(x)E_i(x),
\end{equation}
where \(E_i\) denotes the \(i\)-th expert. M\(^2\)-Merge replaces this layer with
a structurally compressed counterpart containing \(N'<N\) physical experts
and \(N'\) router rows.

As shown in Figure~\ref{fig:overview}, the pipeline has five stages driven by
modality-conditioned evidence. The calibration tokens entering each MoE layer are partitioned
into text tokens \(\mathcal X^T\) and visual tokens \(\mathcal X^V\).
M\(^2\)-Merge first constructs modality-conditioned expert profiles and selects
text-protected, vision-protected, and shared cross-modal centers. This
three-way design protects the retained budget for modality-specific and
cross-modal roles: experts that score similarly on both populations are
retained through the shared role.
M\(^2\)-Merge then
assigns every non-center expert to a center
according to gated-output agreement measured separately on text and visual
tokens. Within each group, SwiGLU neurons are aligned to the center, and the
aligned experts are fused in a center-anchored joint subspace. The router is
finally contracted to the selected centers. All statistics are collected in a
single forward pass, no parameter is updated by gradient descent, and every
stage is applied to every routed MoE layer.

\subsection{Modality-Decoupled Expert Profiling}
For modality \(m\in\{T,V\}\), the tokens routed to expert \(i\) form
\begin{equation}\label{eq:routed-tokens}
\mathcal X_i^m=
\left\{
x\in\mathcal X^m\mid \pi_i(x)>0
\right\}.
\end{equation}
We measure the conditional gated strength of expert \(i\) on modality \(m\) as
\begin{equation}\label{eq:contribution}
S_i^m=
\frac{1}{|\mathcal X_i^m|+\epsilon}
\sum_{x\in\mathcal X_i^m}
\pi_i(x)\left\|E_i(x)\right\|_2,
\end{equation}
which averages routing-weighted response magnitude over tokens that select
the expert. A pooled estimate collapses the two modality-specific scores into
one count-weighted summary and can therefore conceal modality-specific
specialization. We standardize the scores across experts within each modality:
\begin{equation}\label{eq:standard-score}
\widehat S_i^m=
\frac{S_i^m-\mu^m}{\sigma^m+\epsilon},
\end{equation}
where \(\mu^m\) and \(\sigma^m\) are the mean and standard deviation of
\(\{S_i^m\}_{i=1}^{N}\). Standardizing within modality makes the two
coordinates comparable despite the imbalance in token counts, so the profile
\((\widehat S_i^T,\widehat S_i^V)\) measures the relative role of each expert
within each token population. The balanced contribution score is
\begin{equation}\label{eq:balanced-score}
S_i^{\mathrm{bal}}
=
\frac{1}{2}
\left(
\widehat S_i^T+\widehat S_i^V
\right).
\end{equation}
We keep the profile continuous, so experts near the diagonal remain shared
cross-modal candidates. Thus modality decoupling separates text and visual
calibration evidence while preserving experts that serve both populations.

\subsection{Modality-Balanced Center Selection}
Each compressed expert is anchored by one center selected from the original
expert inventory. A single ranked list can spend most retained centers on one
population and leave too few anchors for the other. We therefore first assign
each expert a text, vision, or shared role from its continuous profile. With a
dominance margin \(\gamma\), expert \(i\) is
assigned to
\begin{equation}\label{eq:expert-role}
r_i=
\begin{cases}
T, & \widehat S_i^T-\widehat S_i^V>\gamma,\\
V, & \widehat S_i^V-\widehat S_i^T>\gamma,\\
G, & \text{otherwise},
\end{cases}
\end{equation}
where \(G\) denotes shared cross-modal experts whose two modality scores are
balanced. Let \(\mathcal R_r=\{i:r_i=r\}\) for
\(r\in\{T,V,G\}\). The retained budget is allocated according to the observed
role proportions in the layer:
\begin{equation}\label{eq:center-budget}
\begin{aligned}
(n_T,n_V,n_G)
={}&
\operatorname{Round}_{N'}
\left(
N'\frac{|\mathcal R_T|}{N},
N'\frac{|\mathcal R_V|}{N},
\right.\\
&\left.
N'\frac{|\mathcal R_G|}{N}
\right),
\end{aligned}
\end{equation}
where \(\operatorname{Round}_{N'}\) uses largest remainders, sums to \(N'\),
and gives each non-empty role at least one center.
We first select the text-protected centers
\begin{equation}\label{eq:text-centers}
\mathcal C_T=
\operatorname{ArgTop}_{n_T}
\left(
\{\widehat S_i^T:i\in\mathcal R_T\}
\right),
\end{equation}
followed by the vision-protected centers
\begin{equation}\label{eq:vision-centers}
\mathcal C_V=
\operatorname{ArgTop}_{n_V}
\left(
\{\widehat S_i^V:i\in\mathcal R_V\}
\right),
\end{equation}
and finally the shared centers by the balanced score:
\begin{equation}\label{eq:global-centers}
\mathcal C_G=
\operatorname{ArgTop}_{n_G}
\left(
\{
S_i^{\mathrm{bal}}:i\in\mathcal R_G
\}
\right).
\end{equation}
The complete center set is
\(\mathcal C=\mathcal C_T\cup\mathcal C_V\cup\mathcal C_G\) with
\(|\mathcal C|=N'\). If a role contains fewer candidates than its quota, the
unused slots are reassigned to the remaining roles by the same remainder rule.
Thus a \(20/40/40\) text/vision/shared layer allocates an \(N'=16\) budget in
the same proportion, up to rounding. The quotas adapt to the layer profile: a
layer with many vision-dominant experts allocates more retained centers to
vision than to text, and a layer with few role-specific experts leaves more
capacity for shared centers. Each center defines one group and remains its
anchor throughout alignment and fusion.

\subsection{Modality-Conditioned Gated-Output Grouping}
For expert \(i\), we define its gated contribution on token \(x\) as
\begin{equation}\label{eq:gated-output}
z_i(x)=\pi_i(x)E_i(x),
\end{equation}
which is zero for tokens not routed to expert \(i\) and otherwise follows the
direction of the expert response. For modality \(m\), experts \(i\) and \(j\) are compared over
\(\Omega_{ij}^m=\mathcal X_i^m\cup\mathcal X_j^m\) with the stabilized cosine
similarity
\(\operatorname{cos}_{\epsilon}(a,b)=a^\top b/(\|a\|_2\|b\|_2+\epsilon)\),
yielding the modality-conditioned gated-output similarity
\begin{equation}\label{eq:output-similarity}
\delta_E^m(i,j)=
\frac{1}{|\Omega_{ij}^m|}
\sum_{x\in\Omega_{ij}^m}
\operatorname{cos}_{\epsilon}
\left(
z_i(x),z_j(x)
\right).
\end{equation}
If \(|\Omega_{ij}^m|=0\), we set \(\delta_E^m(i,j)=0\).
We compute the score on the union of tokens routed to either expert. For a
token routed to \(i\) alone, \(\pi_j(x)=0\) and hence \(z_j(x)=0\), so the
summand vanishes. Because cosine normalizes positive
routing weights on co-routed tokens, the similarity should be read as the
co-routing rate of the pair multiplied by their mean output-direction
agreement, and two experts that behave identically but are rarely selected
together are correctly scored as poor merge candidates.

Text and visual similarities are combined symmetrically:
\begin{equation}\label{eq:group-similarity}
\delta_{\mathrm{group}}(i,j)=
\frac{1}{2}
\left[
\delta_E^T(i,j)+\delta_E^V(i,j)
\right].
\end{equation}
This is the pair-level instantiation of the same modality-conditioned
evidence used for profiling. Because each term is computed on its own
population, a pair that agrees only on the dominant modality receives a
limited score. Low best-available similarities mark aggressive budgets where
the requested compression is close to the layer's available redundancy.

The group capacity is determined by the retained-expert budget as
\(C=\lceil N/N'\rceil\). Non-center experts are processed in descending order
of their best available score, and each expert \(j\) is assigned to its
highest-scoring center with remaining capacity:
\begin{equation}\label{eq:assignment}
c^*(j)=
\arg\max_{\substack{c\in\mathcal C\\|G_c|<C}}
\delta_{\mathrm{group}}(c,j).
\end{equation}
This is a greedy approximation to capacity-constrained assignment; processing
in descending order ensures that the most confident pairings are formed before
capacity is consumed. The resulting groups form a partition of the original
expert inventory, with one selected center in each group.

\subsection{Weight-Space Neuron Alignment}
For a SwiGLU expert,
\begin{equation}\label{eq:swiglu}
E_j(x)=
W_{d,j}
\left[
\phi(W_{g,j}x)\odot W_{u,j}x
\right],
\end{equation}
the \(p\)-th rows of \(W_{g,j}\) and \(W_{u,j}\), together with the \(p\)-th
column of \(W_{d,j}\), define one intermediate neuron. This parameterization
is invariant to a joint permutation of the three projections, so functionally
similar experts may store corresponding neurons at different positions.
Direct averaging then destroys the features both encode. For group \(G_c\), the center
\(c\) provides the reference neuron order. We match neuron \(p\) of the
center to neuron \(q\) of expert \(j\) using
\begin{equation}\label{eq:alignment-cost}
\begin{aligned}
C_{pq}^{(c,j)}
={}&
\left\|W_{g,c}^{p,:}-W_{g,j}^{q,:}\right\|_2^2
+
\left\|W_{u,c}^{p,:}-W_{u,j}^{q,:}\right\|_2^2\\
&+
\left\|W_{d,c}^{:,p}-W_{d,j}^{:,q}\right\|_2^2.
\end{aligned}
\end{equation}
The Hungarian algorithm yields a permutation matrix \(P_j\), which is applied
consistently to the three projections:
\begin{equation}\label{eq:neuron-permutation}
\begin{aligned}
\widetilde W_{g,j}&=P_jW_{g,j},
&\widetilde W_{u,j}&=P_jW_{u,j},\\
\widetilde W_{d,j}&=W_{d,j}P_j^\top.
\end{aligned}
\end{equation}
All group members are thereby expressed in the neuron order of the center, and
the transformation is exactly function-preserving for each expert taken alone.

\subsection{Center-Anchored Joint-Subspace Fusion}
For a common matrix orientation, define
\(A_{g,j}=\widetilde W_{g,j}\), \(A_{u,j}=\widetilde W_{u,j}\), and
\(A_{d,j}=\widetilde W_{d,j}^{\top}\). For projection \(p\in\{g,u,d\}\), the
aligned matrices in group \(G_c\) are concatenated as
\begin{equation}\label{eq:group-matrix}
\overline A_{G_c}^{p}
=
\left[
A_{p,j_1}\;
A_{p,j_2}\;
\cdots\;
A_{p,j_{|G_c|}}
\right],
\end{equation}
followed by singular value decomposition
\(\overline A_{G_c}^{p}=U_{G_c}^{p}\Sigma_{G_c}^{p}(V_{G_c}^{p})^\top\).
We retain the smallest projection-specific rank \(r_p\) satisfying
\begin{equation}\label{eq:energy-threshold}
\frac{
\sum_{k=1}^{r_p}(\sigma_k^p)^2
}{
\sum_k(\sigma_k^p)^2
}
\geq\tau,
\end{equation}
with the energy threshold \(\tau\) specified in the experimental setup.
Partitioning the truncated right singular vectors into expert-specific blocks
gives coordinates \(B_j^p\) such that
\begin{equation}\label{eq:subspace-coordinates}
A_{p,j}
\approx
U_{G_c,r_p}^{p}
\Sigma_{G_c,r_p}^{p}
B_j^p.
\end{equation}
Fusing in these coordinates projects each expert onto a basis shared by the
group before averaging, which suppresses low-energy group-specific directions.

Let \(f_j\) denote the balanced calibration routing frequency of expert \(j\).
For center \(c\), define \(s_j(c)\) as \(\widehat S_j^T\) if \(r_c=T\),
\(\widehat S_j^V\) if \(r_c=V\), and \(S_j^{\mathrm{bal}}\) if \(r_c=G\).
The group weights are
\begin{equation}\label{eq:fusion-weights}
\omega_j=
\frac{
f_j\exp(s_j(c))
}{
\sum_{k\in G_c}
f_k\exp(s_k(c))
}.
\end{equation}
Within a group, members are weighted by evidence matched to the role of the
center: text centers use text strength, vision centers use vision strength,
and shared centers use balanced cross-modal strength. We anchor the fusion to
the center with
\begin{equation}\label{eq:center-anchor}
\overline\omega_j
=
\alpha\,\mathbb I[j=c]
+
(1-\alpha)\omega_j.
\end{equation}
The fused canonical projection is
\begin{equation}\label{eq:fused-projection}
A_{\mathrm{merged}}^p
=
U_{G_c,r_p}^{p}
\Sigma_{G_c,r_p}^{p}
\left(
\sum_{j\in G_c}
\overline\omega_jB_j^p
\right),
\end{equation}
from which the fused expert projections
\(W_{g,\mathrm{merged}}\), \(W_{u,\mathrm{merged}}\), and
\(W_{d,\mathrm{merged}}\) are recovered by undoing the orientation. The two
limits of \(\alpha\) are informative. At \(\alpha=0\) the center has no
special status and the group is fused only by the contribution weights in the
shared subspace; at \(\alpha=1\) the non-center members are discarded and the
center is reconstructed through the truncated group subspace. A value
\(\alpha<1\) is what transfers group content into the retained expert, and we
quantify both limits in Figure~\ref{fig:alpha}.

\subsection{Router Reconstruction and Compression Accounting}
Each fused expert is indexed by the router row of its center. We retain
\(W'_{\mathrm{router}}=W_{\mathrm{router}}[\mathcal C,:]\), and retain
router biases and expert-correction biases using the same center
indices. This center-row contraction is a training-free approximation: it
keeps the router anchors that define the groups, while the expert content of
non-centers is transferred through fusion. The reconstructed layer contains
\(N'\) router rows and \(N'\) physical experts.

\begin{table*}[t!]
\centering
\begin{tabular}{@{}l@{\hspace{2.5pt}}c@{\hspace{2.5pt}}c@{\hspace{2.5pt}}c@{\hspace{2.5pt}}c@{\hspace{2.5pt}}c@{\hspace{2.5pt}}c@{\hspace{2.5pt}}c@{\hspace{2.5pt}}c@{\hspace{2.5pt}}c@{\hspace{2.5pt}}c@{\hspace{2.5pt}}c@{\hspace{2.5pt}}c@{}}
\toprule
Method & RealWorldQA & OCRBench & MMStar & MME & POPE & ChartQA & AI2D & DocVQA & SciQA & SEEDBench & TextVQA & Ret.(\%) \\
\midrule
\multicolumn{13}{@{}l}{\textbf{DeepSeek-VL2-Tiny} (64 experts, top-6 routing)} \\
Original & 64.2 & 809 & 45.9 & 1916 & 88.54 & 81.0 & 71.6 & 88.9 & 88.13 & 72.3 & 80.7 & 100.00 \\
\midrule
\multicolumn{13}{@{}l}{\textit{75\% Expert Reduction} (\(N'=16\))} \\
HC-SMoE & 12.0 & 147 & 7.14 & \underline{1198} & 79.4 & 10.8 & 13.5 & 15.9 & 10.8 & 13.3 & 41.24 & 30.59 \\
Sub-MoE & 3.3 & 155 & 4.38 & 968 & 68.1 & 1.4 & 6.7 & 4.9 & 4.6 & 8.3 & 38.48 & 22.02 \\
REAM & \underline{38.3} & \underline{243} & \underline{30.19} & 1102 & \underline{84.4} & \underline{23.4} & \underline{29.1} & \underline{36.4} & \underline{43.2} & \underline{40.1} & \underline{50.15} & \underline{53.22} \\
M\(^2\) & \textbf{41.8} & \textbf{355} & \textbf{36.3} & \textbf{1431} & \textbf{84.8} & \textbf{32.8} & \textbf{34.9} & \textbf{53.8} & \textbf{50.0} & \textbf{43.6} & \textbf{54.77} & \textbf{63.02} \\
\midrule
\multicolumn{13}{@{}l}{\textit{68.75\% Expert Reduction} (\(N'=20\))} \\
HC-SMoE & \underline{38.2} & 330 & 28.16 & \underline{1332} & 84.3 & \underline{35.3} & 33.7 & 48.3 & 45.2 & 38.6 & 42.68 & 57.17 \\
Sub-MoE & 30.1 & \underline{356} & 21.69 & 701 & 50.9 & 28.3 & 26.1 & 46.4 & 34.7 & 28.5 & 42.33 & 44.28 \\
REAM & \underline{38.2} & 321 & \underline{34.27} & 1159 & \underline{86.1} & 35.2 & \underline{36.5} & \underline{54.6} & \underline{49.3} & \underline{48.0} & \underline{54.04} & \underline{61.52} \\
M\(^2\) & \textbf{43.7} & \textbf{473} & \textbf{37.48} & \textbf{1442} & \textbf{87.2} & \textbf{48.0} & \textbf{42.3} & \textbf{67.5} & \textbf{56.1} & \textbf{52.2} & \textbf{58.53} & \textbf{71.33} \\
\midrule
\multicolumn{13}{@{}l}{\textit{62.5\% Expert Reduction} (\(N'=24\))} \\
HC-SMoE & 39.1 & 454 & 30.25 & \underline{1348} & \textbf{82.9} & 38.5 & 35.3 & 58.3 & 44.9 & 43.4 & 50.49 & 62.16 \\
Sub-MoE & \underline{42.5} & \underline{476} & 32.64 & 1027 & \underline{86.4} & 41.2 & 31.8 & 56.6 & 40.0 & 41.3 & 50.41 & 61.02 \\
REAM & 41.7 & 444 & \underline{35.58} & 1303 & 86.2 & \underline{46.8} & \underline{38.1} & \underline{63.3} & \underline{57.3} & \underline{53.4} & \underline{55.63} & \underline{68.43} \\
M\(^2\) & \textbf{48.0} & \textbf{567} & \textbf{37.12} & \textbf{1447} & \textbf{88.1} & \textbf{55.0} & \textbf{44.5} & \textbf{73.6} & \textbf{59.8} & \textbf{56.3} & \textbf{62.42} & \textbf{76.06} \\
\midrule
\multicolumn{13}{@{}l}{\textbf{Kimi-VL-A3B-Instruct} (64 experts, top-6 routing)} \\
Original & 68.1 & 867 & 49.9 & 2185 & 88.43 & 89.44 & 84.9 & 98.69 & 87.27 & 75.57 & 80.56 & 100.00 \\
\midrule
\multicolumn{13}{@{}l}{\textit{75\% Expert Reduction} (\(N'=16\))} \\
HC-SMoE & 19.2 & 303 & 7.9 & 1023 & 80.4 & 5.9 & 7.9 & 25.2 & 9.4 & 16.3 & 16.49 & 28.27 \\
Sub-MoE & 19.5 & 303 & 4.9 & 1008 & 80.6 & 6.0 & 8.0 & 25.4 & 9.0 & 17.2 & 5.48 & 26.58 \\
REAM & \underline{46.3} & \underline{473} & \underline{31.3} & \underline{1259} & \underline{80.9} & \underline{49.4} & \underline{36.6} & \underline{74.5} & \underline{42.3} & \underline{56.4} & \underline{30.81} & \underline{60.87} \\
M\(^2\) & \textbf{56.6} & \textbf{519} & \textbf{35.9} & \textbf{1333} & \textbf{81.9} & \textbf{51.5} & \textbf{41.2} & \textbf{77.6} & \textbf{46.2} & \textbf{62.4} & \textbf{42.06} & \textbf{67.36} \\
\midrule
\multicolumn{13}{@{}l}{\textit{68.75\% Expert Reduction} (\(N'=20\))} \\
HC-SMoE & 43.0 & 421 & 29.6 & 1085 & 73.7 & 33.0 & 26.9 & 64.0 & 29.4 & 45.1 & 34.97 & 52.20 \\
Sub-MoE & 42.4 & 423 & 22.9 & 1096 & 73.6 & 33.0 & 27.6 & 64.3 & 29.5 & 46.2 & 34.31 & 51.13 \\
REAM & \underline{53.9} & \underline{502} & \underline{35.7} & \underline{1388} & \underline{82.2} & \underline{51.3} & \underline{42.4} & \underline{77.5} & \textbf{50.9} & \underline{62.7} & \underline{40.22} & \underline{67.47} \\
M\(^2\) & \textbf{58.2} & \textbf{544} & \textbf{38.3} & \textbf{1432} & \textbf{82.8} & \textbf{55.8} & \textbf{45.0} & \textbf{84.2} & \underline{47.2} & \textbf{66.1} & \textbf{52.80} & \textbf{71.99} \\
\midrule
\multicolumn{13}{@{}l}{\textit{62.5\% Expert Reduction} (\(N'=24\))} \\
HC-SMoE & 50.2 & 515 & 31.3 & 1358 & \textbf{82.9} & 45.0 & 40.3 & 72.9 & 45.1 & 58.3 & 47.74 & 64.68 \\
Sub-MoE & 52.3 & \underline{518} & 33.8 & 1347 & \underline{82.5} & 44.8 & 39.4 & \underline{74.3} & \underline{47.6} & 60.1 & \underline{48.59} & 65.94 \\
REAM & \textbf{59.4} & 524 & \underline{36.7} & \underline{1403} & 81.6 & \underline{50.8} & \underline{46.6} & 78.1 & 50.5 & \underline{63.3} & 51.29 & \underline{70.35} \\
M\(^2\) & \textbf{59.4} & \textbf{598} & \textbf{38.1} & \textbf{1443} & 81.2 & \textbf{61.6} & \textbf{53.4} & \textbf{88.3} & \textbf{58.7} & \textbf{65.0} & \textbf{61.23} & \textbf{76.45} \\
\bottomrule
\end{tabular}
\caption{Scores on 11 VLMEvalKit datasets and equally weighted retained-performance ratios for two multimodal MoE backbones at three retained-expert budgets. Original denotes the uncompressed model. Bold and underlined values indicate the best and second-best compressed methods, respectively. OCRBench and MME are aggregate scores; all other benchmark values are accuracy (\%). \(M^2\) denotes M\(^2\)-Merge.}
\label{tab:merge_full}
\end{table*}

The fused projections are materialized as dense matrices of the original
per-expert shape, so the subspace factorization is used only during fusion and
leaves no runtime indirection. The expert-parameter count of a compressed
layer is therefore exactly \(N'/N\) of the original, the reduction is
independent of the retained rank \(r\), and the compressed checkpoint is a
standard MoE checkpoint that requires no custom kernel.

\section{Experiments}
\subsection{Experimental Setup}
\paragraph{Models and compression settings.}
We evaluate M\(^2\)-Merge on Kimi-VL-A3B-Instruct \citep{kimi2025vl} and
DeepSeek-VL2-Tiny \citep{wu2024deepseekvl2}. Both models contain \(N=64\)
routed experts in every MoE layer and activate six experts per token; top-6
routing is kept fixed in all configurations, so per-token expert FLOPs are
unchanged by compression. We retain \(N'\in\{16,20,24\}\) physical experts
per layer, corresponding to expert reductions of \(75\%\), \(68.75\%\), and
\(62.5\%\). The center allocation \((n_T,n_V,n_G)\) is computed separately
for each MoE layer from the calibration profiles using
\eqref{eq:expert-role}--\eqref{eq:center-budget}.

\paragraph{Calibration and hyperparameters.}
Expert statistics are collected from one forward pass over 1{,}024
image--question pairs sampled from the GQA training set
\citep{Hudson_2019_CVPR}; visual and textual tokens from each sample provide
\(\mathcal X^V\) and \(\mathcal X^T\). Throughout all experiments we use the
numerical constant \(\epsilon=10^{-8}\), the subspace energy threshold
\(\tau=0.99\) in \eqref{eq:energy-threshold}, the role margin \(\gamma=0.5\)
in \eqref{eq:expert-role}, and the center-anchoring weight
\(\alpha=0.8\) in \eqref{eq:center-anchor}. The same
calibration data and retained-expert budgets are used for all methods. All
experiments use a single NVIDIA RTX 5090 GPU.

\paragraph{Evaluation suite.}
We evaluate with VLMEvalKit \citep{duan2024vlmevalkit} using its default evaluation protocols on
RealWorldQA, OCRBench, MMStar, MME, POPE, ChartQA, AI2D, DocVQA, ScienceQA,
SEEDBench, and TextVQA. We report each benchmark on its native scale and
compute Ret.(\%) by normalizing every benchmark score by the corresponding
original-model score before averaging across tasks. Ablations use the first
four benchmarks.

\paragraph{Baselines.}
We compare with three training-free expert-merging methods, each evaluated
with the same number of retained physical experts and run with its released
implementation and default hyperparameters. REAM uses router-weighted
activation statistics to find redundant experts \citep{jha2026ream}, HC-SMoE
clusters experts according to their output behavior \citep{chen2024hcsmoe},
and Sub-MoE performs output-based grouping followed by shared-subspace fusion
\citep{li2026submoe}. All three compute their statistics on the
undifferentiated calibration pool, giving a controlled comparison between
pooled and modality-conditioned consolidation.

\subsection{Main Results}
\begin{figure}[t]
\centering
\includegraphics[width=\columnwidth]{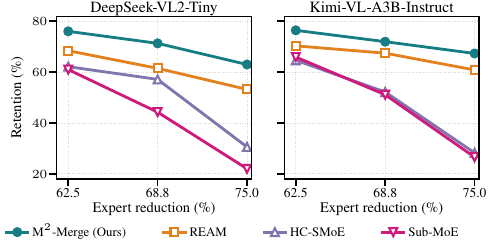}
\caption{Mean retained performance of four merging methods on DeepSeek-VL2-Tiny and Kimi-VL-A3B-Instruct at three expert-reduction rates.}
\label{fig:retention}
\end{figure}

Table~\ref{tab:merge_full} and Figure~\ref{fig:retention} compare all methods
across two backbones and three retained-expert budgets. M\(^2\)-Merge obtains
the highest retained performance in every model--budget setting, and the
margin is largest under the most aggressive \(N'=16\) compression. This trend
matches the premise of modality-conditioned merging: when few experts remain,
pooled redundancy estimates are more likely to remove capacity needed by a
smaller routing population. The strongest gains appear on OCR-, document-, and
scene-text-heavy benchmarks, including OCRBench, DocVQA, and TextVQA, while
the method remains competitive on general visual reasoning tasks. These gains
persist despite calibration on natural-image GQA data, suggesting improved
preservation of visual capacity beyond a dataset-specific pattern.

\begin{figure*}[t!]
\centering
\includegraphics[width=\textwidth]{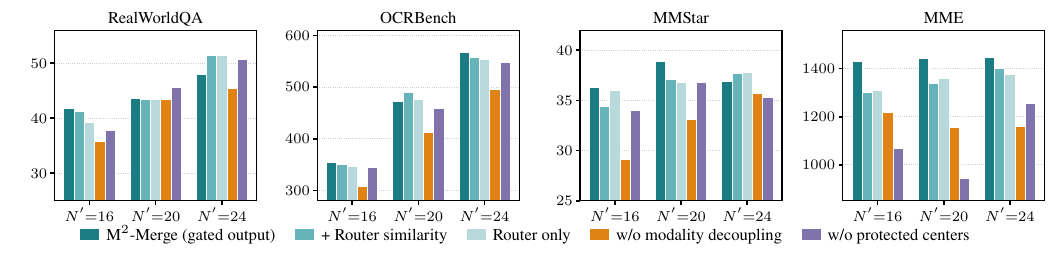}
\caption{Component ablation on DeepSeek-VL2-Tiny over RealWorldQA, OCRBench, MMStar, and MME at three retained-expert budgets.}
\label{fig:component}
\end{figure*}

\subsection{Efficiency}
We next evaluate whether structural expert merging translates into practical
deployment gains.
Table~\ref{tab:efficiency} lists routed-expert parameter count, peak GPU memory,
checkpoint loading time, and decoding throughput for the uncompressed
DeepSeek-VL2-Tiny model and each retained-expert budget. At \(N'=16\),
routed-expert parameters fall from 2422.2M to 605.6M, peak memory from 7.01 to 3.38\,GB,
loading time from 2.5 to 1.0\,s, and throughput rises from 4079.9 to 7114.9
tok/s, a factor of \(1.74\).

These measurements clarify the source of the savings. First, the routed-expert
parameter ratios are exactly \(N'/N\) at all three budgets, confirming
the accounting of the Method section: the subspace factorization is used only
during fusion and the compressed checkpoint is a standard MoE checkpoint.
Second, the memory reduction (\(51.8\%\) at \(N'=16\)) is smaller than the
parameter reduction (\(75.0\%\)) because attention, embedding, and
vision-encoder parameters are untouched; the 3.63\,GB saved corresponds to
the 1816.6M removed expert parameters in bfloat16, and the same identity
holds at \(N'=20\) and \(N'=24\), confirming that the saving comes from
physically removed expert weights. Third, since top-6 routing is preserved,
the \(1.74\times\) throughput gain comes from reduced weight traffic and a
smaller resident expert table under the same activated-expert count. This
memory bottleneck is the premise this paper began from.

\begin{table}[t!]
\centering
\begin{tabular}{@{}lcccc@{}}
\toprule
Config. & Routed Params & Mem. & Load & Tok/s \\
\midrule
Original & 2422.2M & 7.01\,GB & 2.5\,s & 4079.9 \\
\(N'=24\) & 908.3M & 3.98\,GB & 1.2\,s & 5899.6 \\
\(N'=20\) & 756.9M & 3.68\,GB & 1.0\,s & 6368.0 \\
\(N'=16\) & 605.6M & 3.38\,GB & 1.0\,s & 7114.9 \\
\bottomrule
\end{tabular}
\caption{Routed-expert parameter footprint, peak GPU memory, checkpoint loading time, and decoding throughput (tokens/s) for DeepSeek-VL2-Tiny at three retained-expert budgets.}
\label{tab:efficiency}
\end{table}

\subsection{Ablation Studies}
\begin{figure}[t!]
\centering
\includegraphics[width=\columnwidth]{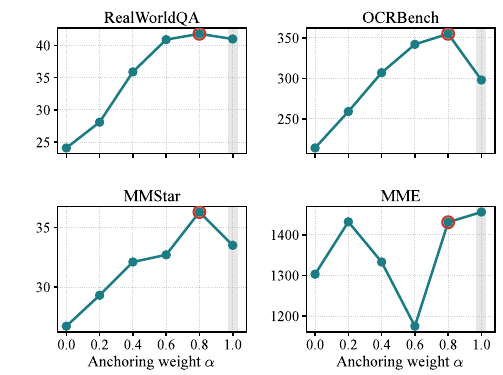}
\caption{Four-benchmark sweep of the center-anchoring weight \(\alpha\) for DeepSeek-VL2-Tiny at \(N'=16\).}
\label{fig:alpha}
\end{figure}

Ablations use DeepSeek-VL2-Tiny. Figure~\ref{fig:component} evaluates group
formation, while Table~\ref{tab:fusion} and Figure~\ref{fig:alpha} evaluate
fusion after groups are fixed.

\paragraph{Group formation.}
Figure~\ref{fig:component} separates modality decoupling, protected centers,
and the grouping signal. Removing modality decoupling produces the largest
losses: at \(N'=16\), RealWorldQA, OCRBench, MMStar, and MME decrease by 5.9,
46, 7.2, and 213 points, respectively, and OCRBench/MME also fall sharply at
the two larger budgets. Removing protected centers consistently hurts
OCRBench, MMStar, and MME, with MME drops of 361, 498, and 190 points at
\(N'=16,20,24\). Gated-output grouping outperforms router-only grouping in
nine of twelve comparisons and raises MME by 123, 84, and 71 points. Together,
these results separate modality-aware group formation from the pairwise signal.

\begin{table}[t!]
\centering
\begin{tabular}{@{}lrrrr@{}}
\toprule
Variant & RWQA & OCR & MMStar & MME \\
\midrule
M\(^2\) (full) & \textbf{41.8} & \textbf{355} & \textbf{36.3} & \textbf{1431} \\
w/o align. & 41.0 & 353 & 34.5 & 1425 \\
w/o subspace & 39.9 & 346 & 35.3 & 1408 \\
\bottomrule
\end{tabular}
\caption{Effects of neuron alignment and shared-subspace fusion on four DeepSeek-VL2-Tiny benchmarks at \(N'=16\).}
\label{tab:fusion}
\end{table}

\paragraph{Fusion and anchoring.}
Table~\ref{tab:fusion} isolates the two parameter-level components at
\(N'=16\). Removing Hungarian alignment in \eqref{eq:neuron-permutation}
causes small drops, while replacing
\eqref{eq:group-matrix}--\eqref{eq:fused-projection} with direct averaging is
more harmful, especially on OCRBench and MME. Figure~\ref{fig:alpha} varies
\(\alpha\) around the pre-set value used in all main results: \(\alpha=0.8\)
is best or tied best on RealWorldQA, OCRBench, and MMStar, while
\(\alpha=1.0\) is highest on MME.

\section{Conclusion}
We introduced M\(^2\)-Merge, a training-free framework for structurally merging experts in pretrained multimodal MoE models. The method uses adaptive text, vision, and shared-center quotas, modality-conditioned grouping, and center-anchored subspace fusion to preserve modality-specific capacity in a smaller expert inventory. Across two backbones, three budgets, and 11 benchmarks, it improves the accuracy--compression trade-off while removing \(51.8\%\) of peak memory at \(75\%\) expert reduction.

\section{Limitations and Future Work}
M\(^2\)-Merge adopts a uniform retained-expert budget \(N'\) across layers and
allocates text, vision, and shared centers according to their observed role
proportions. This design keeps merging training-free, avoids costly
layer-specific search, and yields a standard compressed checkpoint without
additional inference operations. Its limitation is that a fixed budget cannot
fully capture dynamic layer-wise capacity requirements. Layers can differ in
their redundancy, modality specialization, and sensitivity to expert removal,
so proportion-based quotas may retain either more or less capacity than a
particular layer needs. Future work will explore utility-aware budgets for
layer sensitivity and asymmetric redundancy.
\bibliography{aaai2027}
\end{document}